\documentclass[11pt]{article}

\usepackage[preprint]{acl}

\usepackage{times}
\usepackage{latexsym}

\usepackage[T1]{fontenc}
\usepackage[utf8]{inputenc}

\usepackage{microtype}

\usepackage{inconsolata}

\usepackage{graphicx}

\usepackage{xcolor}
\usepackage[normalem]{ulem}

\newcommand{\DIFdel}[1]{%
    \textcolor{red}{\sout{#1}}%
}

\newcommand{\DIFadd}[1]{%
    \textcolor{blue}{\uline{#1}}%
}

\usepackage{pdfpages}
\title{RhaetoChat: Post-edited Chat Data for Rhaeto-Romance Languages}

\author{
  \textbf{Angela Heldstab\textsuperscript{1}} \quad
  \textbf{Samuel Frontull\textsuperscript{2}} \quad
  \textbf{Ignacio Pérez Prat\textsuperscript{3}}\\
  \textbf{Jannis Vamvas\textsuperscript{1}} \quad
  \textbf{Paul Videsott\textsuperscript{4}}
\\
\\
  \textsuperscript{1}University of Zurich \quad
  \textsuperscript{2}University of Innsbruck\\
  \textsuperscript{3}Lia Rumantscha \quad
  \textsuperscript{4}Free University of Bozen-Bolzano
\\
  \small{
    \textbf{Correspondence:} \href{mailto:angela.heldstab@uzh.ch}{angela.heldstab@uzh.ch}
  }
}

\begin{document}
\maketitle
\begin{abstract}
We present a dataset of machine-translated prompts and high-quality post-edited responses for nine Rhaeto-Romansh (six Romansh and three Ladin) varieties. The dataset contains 352 human-written German prompts, selected from the publicly available OASST2 corpus, which were answered by Mistral-Large-3, and the resulting prompt–response pairs were automatically translated using available neural machine translation systems. A subset of the machine-translated responses (1,388 in total) was subsequently post-edited by native speakers, yielding high-quality, human-annotated text for languages in which such resources are nearly unavailable. To our knowledge, this is the first dataset with post-edited chat data covering the Rhaeto-Romance language area in such variety-level granularity. The dataset\footnote{\href{https://huggingface.co/datasets/ZurichNLP/rhaetochat}{https://huggingface.co/datasets/ZurichNLP/rhaetochat}} is released to support any future developments in Natural Language Processing tools for Romansh and Ladin.
\end{abstract}

\section{Introduction}
The dataset presented by this paper contains 352 human-written prompts in German, automatically translated into eight Rhaeto-Romance varieties and partially post-edited in nine varieties, namely Rumantsch Grischun, Sursilvan, Sutsilvan, Surmiran, Puter, Vallader, Ladin Dolomitan, Ladin dla Val Badia (short: Val Badia), Gherdëina. It also contains the corresponding LLM-generated and machine-translated responses. Of those responses, a total number of 1,388 covering all varieties has further been post-edited by native speakers, yielding high-quality data that may easily be compared to the original machine-translated version. 

Large Language Models (LLMs) tend to perform well in open-ended question answering in high-resource languages. However, their performance remains limited in low-resource languages \cite{alam2024llms}.
% JV: Commenting out because it seems to argue against the approach we're taking in this paper
%Data augmentation through machine translation remains an efficient approach \cite{sennrich-etal-2016-improving}. However, naïvely applied back-translation relies on assumptions about the comparability of source- and target-language data that do not necessarily hold across culturally and geographically distant language communities. In particular, source-target domain mismatch can substantially reduce its effectiveness in low-resource settings \cite{shen-etal-2021-source}. Moreover, conventional machine translation systems may fail to adequately preserve or adapt culturally specific references \cite{conia-etal-2024-towards, singh-etal-2024-translating}, while synthetic data generation may introduce hallucinated content \cite{lee2018hallucinations}.
%While noisy data can improve model robustness and provide additional training signals, its contribution to translation quality is not guaranteed and depends on the availability of sufficiently high-quality training data  \cite{khayrallah-koehn-2018-impact, poncelas-etal-2018-investigating}.\\
%At the same time, there lies great value in expanding datasets to minority groups.
Previous research has shown that even small, high-quality datasets can significantly improve the performance of LLMs, as fine-tuning allows for effective transfer-learning \cite{maillard-etal-2023-small, wu-etal-2024-far}.
%Previous experiences with the Rhaeto-Romance-speaking communities have shown that the interest in using a technology in their native language is high. The importance of both culturally aware datasets and community engagement has similarly been outlined in recent surveys \cite{hossain2026advancing, agrawal2026bridging}. \\
We have selected a number of 352 German prompts from the publicly available dataset OASST2 \cite{oasst2}, 
%as described in Section \ref{subsec:promptsel}
and generated responses with Mistral %(see Section \ref{sec:selectllm})
which were then translated to eight varieties using both a neural machine translation (NMT) system for all six written Romansh varieties, as well as an NMT system for two Ladin varieties\footnote{The Tradutur Ladin is only available for Val Badia and Gherdëina.}. This leads to a fully parallel machine-translated instruction-following dataset covering all six Romansh varieties and two of six Ladin varieties with German as the pivot language, building on ALAS \cite{vamvas2026translation} for Romansh varieties and Tradutur Ladin by \citet{frontull2024traduzione} for the Ladin varieties. To ensure that there was high-quality data within our set, we let native speakers post-edit the machine-translated responses. The prompts for the Ladin varieties, including Ladin Dolomitan, were also post-edited. With this, we create a partially parallel, human post-edited subset of 1,388 responses, constituting, to the best of our knowledge, the largest collection of native-speaker-verified LLM responses in these nine languages. \\
We further offer both a quantitative analysis of our dataset's composition and the Human-targeted Translation Edit Rate between machine-translated and post-edited text, and lastly, qualitative feedback from our native-speaker post-editors, who report practical challenges such as missing vocabulary and hallucinated translations, which any similar effort for low-resource languages will have to confront as well. The dataset may serve for finetuning, as an evaluation resource for multilingual LLMs and NMT systems in Rhaeto-Romance, as a benchmark for variety-aware language technology, or as a reusable methodology for other under-resourced language communities that wish to build comparable resources.

\paragraph{Related Work}
Comparable datasets have also been developed for other low-resource languages. Bactrian-X \cite{li2024bactrian} provides a machine-translated collection of instruction-response pairs in 52 languages, based on English Alpaca- and Dolly-style data. Aya \cite{singh2024aya}, in contrast, relies on contributions from native speakers to collect prompts and responses across 65 languages. Okapi \cite{lai2023okapi} presents a multilingual instruction-tuning framework based on supervised fine-tuning and reinforcement learning from human feedback (RLHF), introducing instruction and response-ranking data across 26 languages.

\section{Language Overview}
The two language continuums Romansh and Ladin can both be considered part of the Rhaeto-Romance group of Romance languages, together with Friulan \cite{videsott+2020}. The languages we are focusing on are all six of the written Romansh varieties, as well as three of the six Ladin varieties, which are sometimes referred to as `idioms'.

%\begin{figure}
 %   \centering
    % <a href="https://commons.wikimedia.org/wiki/File:Rhaeto-Romance_languages.png">Sajoch</a>, <a href="https://creativecommons.org/licenses/by-sa/3.0">CC BY-SA 3.0</a>, via Wikimedia Commons
  %  \includegraphics[width=\columnwidth]{include/Rhaeto-Romance_languages.png}
   % \caption{The Rhaeto-Romance languages Romansh, Ladin, and Friulan are spoken in the east of Switzerland and Northern Italy. Source: ArnoldPlaton, Image based on a map by Júlio ``Tintazul'' Reis, CC BY-SA 3.0. via Wikimedia Commons}
    %\label{fig:figure1}
%\end{figure}

\begin{figure}
    \centering
    \includegraphics[width=\columnwidth]{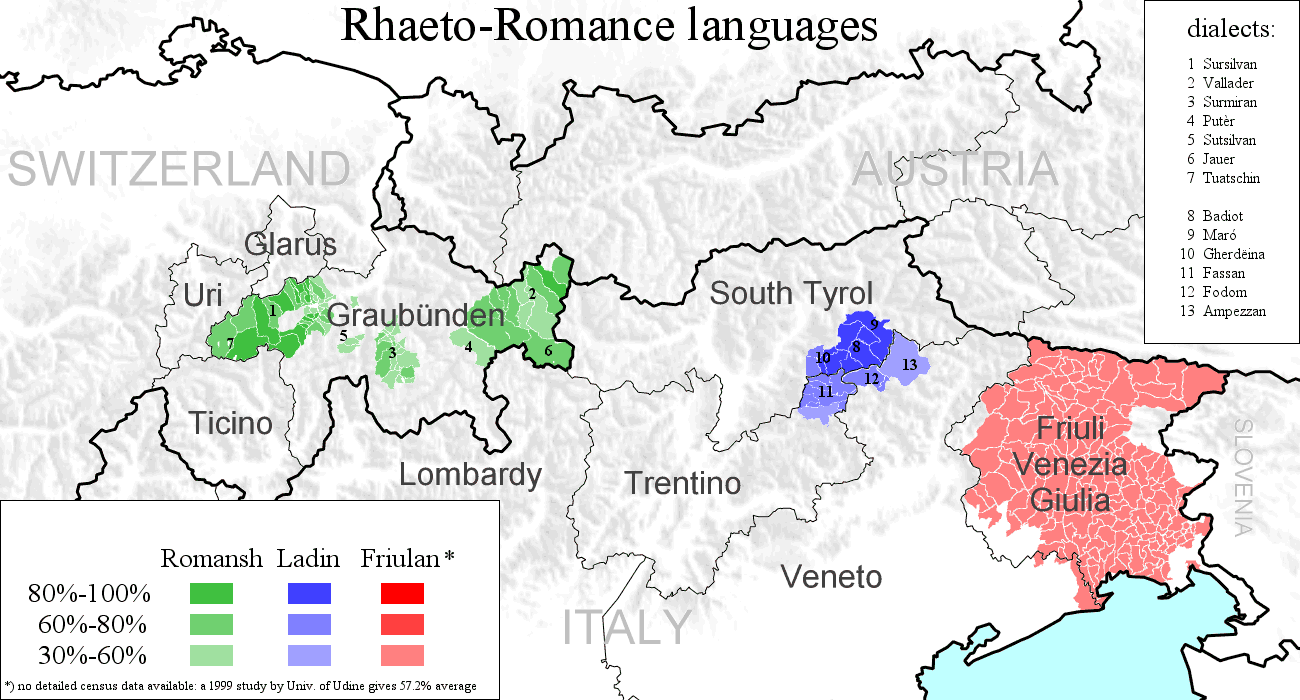}
    \caption{The Rhaeto-Romance languages Romansh, Ladin, and Friulan are spoken in the east of Switzerland and Northern Italy. This paper covers 6 Romansh and 3 Ladin varieties. Source: \href{https://commons.wikimedia.org/wiki/File:Rhaeto-Romance_languages.png}{Sajoch}, \href{https://creativecommons.org/licenses/by-sa/3.0}{CC BY-SA 3.0}, via Wikimedia Commons}
    \label{fig:figure1}
\end{figure}

\subsection{Romansh}
Romansh is an official language of Switzerland and a minority language spoken in the Swiss canton of Grisons. While it is considered endangered, it may be argued that it should not be called a single language \cite{caviezel1993geschichte}, but rather a continuum that has no overarching language variety. The spoken languages can be divided into five territories within Grisons, with each of the five having their own written tradition, with its own standardized orthography and literary tradition. These standardizations are called `idioms', whose first religious and literary publications are recorded in the 1500s. %date back to the 1500s with religious and literary publications
They were further emphasized as there remains a lack of a centralized and common cultural space \cite{grunert2024raetoromanisch}.
Sursilvan, with an estimated 50\% of the Romansh speakers, and Vallader (20\%) are the most spoken idioms. Surmiran (10\%) and Puter (12\%) claim the middle, while Sutsilvan remains the least spoken idiom at 3\% of the Romansh speakers \cite{furer2005aktuelle}.
Rumantsch Grischun (RG) is not an idiom standardized based on spoken language, but rather a constructed language, largely based on Sursilvan, Surmiran, and Vallader \cite{liver_ratoromanisch_2010}. It was explicitly introduced as complementary to existing languages, intended for official, i.e. governmental and institutional communication \cite{coray_von_2008}. For official publications by the canton and the federal government, RG is thus used. Most Romansh speakers, however, have passive knowledge of RG at best, as both school and work usually require and can be navigated in their native idioms rather than RG. % use their native idioms both in school and at work
As such, there is an increasing interest in improving variety-aware language processing applications, and thus in introducing more datasets that aid in the pursuit of this goal. Recent work includes the parallel corpus of \citet{hopton2026mediomatix} and the WMT24++ benchmark extension by \citet{vamvas2025expanding}.

\subsection{Ladin}
Ladin is spoken by approximately 20,000 people in Northern Italy, and may be categorized in five varieties (Ladin dla Val Badia, Fascian, Anpezon, Fodom, and Gherdëina), where each variety is also called an `idiom' \cite{videsott2023ladins, frontull-moser-2024-rule}. The standardized version Ladin Dolomitan is not officially recognized and speakers are relatively unfamiliar with variants other than their own \cite{connor2023ladin}.
The availability of data correlates with the administrative and political degree of recognition of the languages. As such, Val Badia and Gherdëina, which are officially recognized in South Tyrol, enjoy robust backing in administration, education, and media. In South Tyrol, there are about 20,000 speakers. Fascia coexists with a strong presence of Italian, while Fodom and Anpezo are spoken in regions where the official status of the language is more limited, as reported by \citet{frontull2025bringing}.
Ladin is significantly low-resourced, and there is little research that has been done on the computational processing of this language with its varieties. There exists an NMT system for the Ladin of Val Badia \cite{frontull2024traduzione}, as well as a dataset for Fascia Ladin \cite{valer2024nesciun}. Recently, a synthetic NLP benchmark focusing on Val Badia has also been introduced \cite{nuha2026towards}.
While digitized monolingual data exists (for example the Ladin newspaper La Usc di Ladins), there is little parallel data. One example is % a Val Badia-Italian dictionary \cite{moling2016dizionario}, or 
the introduction of Val Badia and Gherdëina to FLORES+ \cite{frontull2025bringing}, including a Val-Badia–Gherdëina parallel dataset and a Gherdëina–Italian parallel dataset. 

\section{Dataset Collection}
For the final dataset, we opted to include all six Romansh varieties and a selection of three Ladin idioms, namely Val Badia, Gherdëina, and Ladin Dolomitan. This correlates, to a degree, with the overall availability of data and MT systems.

\subsection{Prompt Selection}
\label{subsec:promptsel}
The prompts used were selected from the German Open Assistant 2 dataset (OASST2 by \citealt{oasst2}), which contains human-generated and human-annotated conversation examples between a user and an assistant in a variety of languages. Out of the German prompts, we automatically filtered out all prompts flagged as spam, inappropriate, language mismatch, hate speech, as well as sexual content. In addition, the quality that had been estimated by human reviewers throughout the data collection and annotation of OASST2 should be above 0.6 for our selection, while we ensured that all prompts have been checked by at least two reviewers. We manually reviewed the pre-selected prompts to exclude all prompts that were heavily reliant on context from previous responses or otherwise not useful (i.e., content such as ``thank you''). In addition, we excluded other prompts that we did not deem appropriate (e.g., highly specific medical or chemical questions).
This led to a final number of 352, and we restricted the number of prompts we considered `technical' in this selection to 50, given their relative domain-specificity to more technical matters.

\subsection{LLM-generated Responses}
\subsubsection{Selection of LLM}
\label{sec:selectllm}
To generate the responses to the prompts, we decided to use Mistral-Large-3, as it uses the more permissive Apache 2.0 License.
%While there are comparable models that perform similarly well, we decided to prioritize models trained in Europe, as it is research carried out within Europe regarding languages spoken in Europe.

\subsubsection{Generation of responses}
The prompts sent to Mistral-Large-3 were joined with a system message asking the LLM to keep its response short, i.e., two paragraphs, and not use any formatting like bullet points. This configuration was used in 80\% of cases. In the other 20\%, the system message only asked the LLM to be helpful. The motivation behind this choice was to have a good mix of shorter and longer responses. The exact instructions can be found in Appendix~\ref{sec:prompt}.
In only two cases of the latter 20\%, the responses had to be regenerated for ALAS to be able to translate them due to their length.

\subsection{Machine Translation}
The LLM-generated responses as well as the prompts were translated by ALAS for Romansh \cite{vamvas2026translation}
and a system that was developed to automatically translate into Ladin Val Badia \cite{frontull-moser-2024-rule} and Ladin Gherdëina \cite{frontull2025bringing}. The Ladin Dolomitan version was human-adapted based on the post-edited version of Ladin Gherdëina.

\subsection{Post-Editing}
The post-editing was done by native speakers that we recruited through Lia Rumantscha for the Romansh varieties, and by one of our native-speaking authors for the Ladin varieties. % @Paul is this fine? we can also say that "we" did the Ladin varieties

\subsubsection{LITRA} % @Samuel how do you want to call it? & feel free to adapt this draft
For post-editing, we used a tool that we recently developed called \textbf{LI}nuga \textbf{T}ranslation \textbf{R}esource \textbf{A}pplication\footnote{\href{https://github.com/schtailmuel/litra}{https://github.com/schtailmuel/litra}}, literally ``ladder'' in Ladin. On its interface, the original German and the machine-translated prompt are shown, as well as the response in the source language (German) and the machine-translated response in the respective variety. The machine-translated response can be edited as well as formatted with shortcuts for Markdown-formatting. Before saving, a few automatic quality checks run, i.e. for the row-count or potentially untranslated words. Users have the opportunity to ignore and continue or to adapt the translation further. The tool also offers the option to flag the source text in case it should be substantially wrong in regard to its content, or to leave comments for reviewers to see when reviewing the annotation.

\subsubsection{Post-Editors}
All post-editors were given an introduction to the project and the tool with an explanation of how to use it and the opportunity to ask any questions that may arise. In addition, they received linguistic guidelines prepared by Lia Rumantscha, as well as written guidelines containing the information given verbally during the introduction. The post-editors were informed about and agreed to the publication of the final dataset.
We allocated a fixed, equal time budget for our post-editors.  We also wanted to ensure that annotators would only post-edit responses they felt fully comfortable with, and to ensure some degree of diversity despite the relatively small size of the dataset. For this reason, some responses were post-edited in some Romansh varieties while not in others. For Ladin, the post-edited samples are mostly the same for all three varieties.

\section{Dataset}
The dataset may be accessed via HuggingFace as a JSONL-file.\footnote{\href{https://huggingface.co/datasets/ZurichNLP/rhaetochat}{https://huggingface.co/datasets/ZurichNLP/rhaetochat}} Each line contains the message id, as well as the prompt in German. Ladin also contains a post-edited version for these prompts. Further, all contain the original German response generated by Mistral, the machine-translated response (except for Ladin Dolomitan), and, in case it exists, the post-edited response. %Lastly, the language that the responses are in is also indicated.

\begin{table*}[t]
    \centering
    \begin{tabular}{lrrr@{\hspace{0.3em}}r r}
        \hline
        \textbf{Language} & \textbf{Prompt (MT)} & \textbf{MT text} & \multicolumn{2}{l}{\textbf{PE text}} & \textbf{Total} \\
        \hline
        LD         & 7,783 & 21,658 & 21,087 & (+ 1,608) & \textbf{52,136} \\
        Gherdëina  & 7,777 & 118,344 & 21,658 & (+ 1,650) & \textbf{149,429} \\
        Val Badia  & 7,632 & 115,687 & 19,498 & (+ 1,522) & \textbf{144,339} \\
        RG         & 7,322 & 111,414 & 15,462 &           & \textbf{134,198} \\
        Sursilvan  & 7,203 & 107,488 & 45,927 &           & \textbf{160,618} \\
        Surmiran   & 7,241 & 110,119 & 50,657 &           & \textbf{168,017} \\
        Sutsilvan  & 7,375 & 110,213 & 27,821 &           & \textbf{145,409} \\
        Puter      & 7,204 & 109,824 & 86,568 &           & \textbf{203,596} \\
        Vallader   & 7,127 & 109,784 & 110,771 &          & \textbf{227,682} \\
        \hline
    \end{tabular}
    \caption{Token counts for Romansh and Ladin using whitespace tokenization. The target instructions for the Ladin idioms are indicated in parentheses next to the post-edited responses and included in the total.}
    \label{tab:token-counts}
\end{table*}

\begin{table*}
  \centering
  \setlength{\tabcolsep}{3.8pt}
  \begin{tabular}{lrrrrrrrrr}
    \hline
    \textbf{Language} & \textbf{LD} & \textbf{Gherdëina} & \textbf{Val Badia} & \textbf{RG} & \textbf{Sursilvan} & \textbf{Surmiran} & \textbf{Sutsilvan} & \textbf{Puter} & \textbf{Vallader} \\
    \hline
    LD & \textbf{102} & 102 & 100 & 14 & 55 & 51 & 18 & 84 & 102 \\
    Gherdëina & 102 & \textbf{103} & 100 & 14 & 56 & 52 & 18 & 85 & 103 \\
    Val Badia & 100 & 100 & \textbf{100} & 14 & 53 & 50 & 18 & 83 & 100 \\
    RG & 14 & 14 & 14 & \textbf{45} & 18 & 16 & 13 & 36 & 45 \\
    Sursilvan & 55 & 56 & 53 & 18 & \textbf{160} & 80 & 32 & 129 & 160 \\
    Surmiran & 51 & 52 & 50 & 16 & 80 & \textbf{165} & 34 & 129 & 165 \\
    Sutsilvan & 18 & 18 & 18 & 13 & 32 & 34 & \textbf{81} & 65 & 81 \\
    Puter & 84 & 85 & 83 & 36 & 129 & 129 & 65 & \textbf{280} & 280 \\
    Vallader & 102 & 103 & 100 & 45 & 160 & 165 & 81 & 280 & \textbf{352} \\
    \hline
  \end{tabular}
  \caption{Number of post-edited parallel segments}
  \label{tab:pe-parallel}
\end{table*}

\begin{table}[t]
    \centering
    \begin{tabular}{lr}
    \hline
    Lang & HTER \\
    \hline
    LD & 31.85\% \\ %  31.8537487551572 \\
    Gherdëina & 37.2\% \\ % 37.196417028349806 \\
    Val Badia & 33.5\% \\% 33.48035695968817 \\
    RG        & 20.7\% \\% 20.65062734445738 \\
    Sursilvan & 19.9\% \\% 19.87937378883881 \\
    Surmiran  & 5.5\% \\% 5.456304163294313 \\
    Sutsilvan & 12.8\% \\% 12.828438948995363 \\
    Puter     & 9.1\% \\% 9.14772202199427 \\
    Vallader  & 7.5\% \\% 7.476686136263101 \\
    \hline
  \end{tabular}
  \caption{Human-targeted Translation Edit Rate, calculated by contrasting the machine translated version with the post-edited version.}
  \label{tab:hter}
\end{table}

\subsection{Post-editor's feedback}
A part of the post-editors' feedback was being faced with a great amount of vocabulary that simply does not (yet) exist in the dictionaries of their languages, which at times also led the machine translation systems to hallucinate.
The post-editors further reported being challenged by the grand diversity of topics that they were normally not used to, as well as a relative depth to the topics themselves. A shared hope was that the post-editing work itself could contribute to the vocabulary of the languages. This increased the workload: Multiple post-editors reported having to spend time simply to look up words, and to create words or expressions that fit the idiom they were working on. One post-editor noted that Mistral tended to use highly specific terms (e.g., using a specific flower name to illustrate a point) or use technical language even for non-technical prompts, for which terms do not necessarily exist in these low-resourced languages. That the discourse traditions for such topics are also lacking in low-resource languages further add to the challenges of such work.
One post-editor remarked that some texts had none, or up to 100 mistakes, with those that had none being mostly in texts that described a specific activity. An example that fits this description would be a recipe for a Pizza, as can be found in the Appendix \ref{app:pizza}.
Multiple post-editors further reported that the work, though challenging, was very interesting to them, and that they are looking forward to future developments.

\subsection{Statistics}
The final dataset contains between 45 and 352 post-edited responses, depending on the variety. % The exact numbers can be gathered from Table \ref{tab:pe-parallel}.

\subsubsection{Token count}
We analyze the number of tokens per language for all nine Rhaeto-Romance varieties, shown in Table \ref{tab:token-counts}. With 134,198 tokens, we have the least post-edited text for RG. Vallader contains the highest number of tokens, as it has had all its responses post-edited, while Puter, with the second-most post-edited responses, correspondingly is present with the second-highest number of tokens.
Sursilvan has less post-edited text than Surmiran despite its higher speaker count. This likely relates to our post-editors working at different speeds and availabilities. As the prompts were also post-edited for the Ladin varieties, the token count is shown in brackets in Table \ref{tab:token-counts}. Additionally, as the prompts were not sorted by the response length, either, post-editors might have worked on a different number of longer vs. shorter responses, which further has an impact on the token count.

\subsubsection{Parallel segments}
We further analyzed how many of the post-edited responses could be considered parallel. In Table \ref{tab:pe-parallel}, we show the exact number of parallel segments (i.e., same identifier) per language combination.
The three Ladin varieties are mostly parallel in that Ladin Dolomitan, Val Badia, and Gherdëina have had the same 100 segments post-edited, while Gherdëina has three and Ladin Dolomitan two more post-edited responses.
Vallader has had all 352 responses post-edited, which is why the number of parallel segments is equal to the number of total segments in each language. There are currently no segments that are fully parallel through all languages.

\subsubsection{HTER}
We measure HTER, the Human-targeted Translation Edit Rate \cite{snover2006study}, to approximate the required post-editing effort. This indicates the distance between our machine-translated texts and their post-edited version. While, put simply, ``HTER itself is defined as the minimum number of edits needed to change the MT output so that it matches exactly the reference, normalized
by the length of the reference'' \cite{specia2010estimating}, we did not instruct post-editors to make only the minimum amount of edits necessary for a fluent and adequate translation.

\subsubsection{Levenshtein distance}
We measured the Levenshtein distance \cite{1966Levenshtein} between the machine-translated responses and the post-edited responses and report them by language in Appendix \ref{app:levdis}. In addition, we display the average edits per segment and the normalised edit distance. For Ladin Dolomitan, the distance is between the post-edited Gherdëina texts and the post-edited Ladin Dolomitan texts.
Due to not all post-editors working on the same number of segments, or the same segments, the results of the various languages are not fully comparable. However, they give an insight in the approximate workload invested.

\section{Discussion and Conclusion}
We present a multilingual post-edited chat dataset that is fully parallel in its machine-translated text between eight low-resource languages and German, and partially parallel with high-quality post-edited text for nine Rhaeto-Romance low-resource languages. To achieve this, we have worked with a total of eight native speakers.
Beyond the raw resource, our experience yields a number of lessons for comparable projects. First, the combination of automatic translation and time-boxed human post-editing proved to be a viable strategy for producing verified data in nine low-resource varieties simultaneously. Second, the feedback of our post-editors shows that the bottleneck for such work is often not the annotation process itself, but the lexical gap: a substantial share of the editing effort went into creating or researching terminology that simply did not exist in the dictionaries of the respective idioms. This suggests that projects of this kind do not only consume linguistic resources, but actively produce them, since the newly coined terms and expressions documented by the post-editors may feed back into dictionaries and standardization efforts. Third, the uneven distribution of post-edited text across varieties, ranging from 45 to 352 responses, illustrates how strongly outcomes depend on the availability, speed, and working conditions of native speakers, a factor that any comparable effort should plan for explicitly.
Future work involving this dataset may be manifold, starting with work to make it fully parallel. The dataset could be extended with additional prompts, in particular domain-specific ones covering areas such as law, health, or education, where minority-language speakers currently depend on dominant languages for digital assistance. The post-edited subset could serve as training or evaluation material for improved NMT systems and for automatic post-editing, which would in turn reduce the cost of future data creation. The machine-translated and post-edited responses moreover invite comparative studies of the quality of current LLMs and translation systems across the individual idioms, and they may function as a variety-aware benchmark for multilingual models. Finally, we hope that the dataset stimulates the development of the first instruction-following chatbots for Romansh and Ladin speakers, which is a technology that, judging by the enthusiasm and engagement of the communities involved thus far, would be met with genuine interest and use.

\section*{Limitations}
This dataset is a small selection of various prompts, which do not reflect the entire realm of possible prompts, and it must be considered that it has been gathered from a biased original dataset (OASST2), biased in that its creators may already be relatively filtered out (including technically able persons, as well as mostly young men from a Western or rather European background).
%Some responses may not be post-edited for all nine varieties. This is a risk that we accepted as we wanted to prioritize them feeling comfortable in their work.

\section*{Acknowledgments}
This work was created in partnership with Microsoft AI for Good Lab under the LINGUA initiative.
We thank our post-editors for their excellent work and interest in our research.

\bibliography{custom,anthology-1,anthology-2}

\begin{thebibliography}{26}
\providecommand{\natexlab}[1]{#1}

\bibitem[{Alam et~al.(2024)Alam, Chowdhury, Boughorbel, and Hasanain}]{alam2024llms}
Firoj Alam, Shammur~Absar Chowdhury, Sabri Boughorbel, and Maram Hasanain. 2024.
\newblock Llms for low resource languages in multilingual, multimodal and dialectal settings.
\newblock In \emph{Proceedings of the 18th conference of the European chapter of the association for computational linguistics: tutorial abstracts}, pages 27--33.

\bibitem[{Caviezel(1993)}]{caviezel1993geschichte}
Eva Caviezel. 1993.
\newblock \href {https://doi.org/10.5169/seals-859065} {{G}eschichte von {V}erschriftung, {N}ormierung und {S}tandardisierung des {S}urselvischen}.
\newblock \emph{Societad Retorumantscha}.

\bibitem[{Connor(2023)}]{connor2023ladin}
Anthony Connor. 2023.
\newblock \emph{Ladin perspectives on language and identity in the Central Dolomites of Northern Italy}.
\newblock Ph.D. thesis, University of Sheffield.

\bibitem[{Coray(2008)}]{coray_von_2008}
Renata Coray. 2008.
\newblock \emph{Von der {Mumma} {Romontscha} zum {Retortenbaby} {Rumantsch} {Grischun} : rätoromanische {Sprachmythen}}.
\newblock Cultura alpina. Institut für {K}ulturforschung {G}raubünden, Chur.

\bibitem[{Frontull and Moser(2024{\natexlab{a}})}]{frontull-moser-2024-rule}
Samuel Frontull and Georg Moser. 2024{\natexlab{a}}.
\newblock \href {https://doi.org/10.18653/v1/2024.loresmt-1.13} {Rule-based, neural and {LLM} back-translation: Comparative insights from a variant of {L}adin}.
\newblock In \emph{Proceedings of the Seventh Workshop on Technologies for Machine Translation of Low-Resource Languages (LoResMT 2024)}, pages 128--138, Bangkok, Thailand. Association for Computational Linguistics.

\bibitem[{Frontull and Moser(2024{\natexlab{b}})}]{frontull2024traduzione}
Samuel Frontull and Georg Moser. 2024{\natexlab{b}}.
\newblock Traduzione automatica" neurale" per il ladino della {Val Badia}.
\newblock \emph{Ladinia}, 48:119--144.

\bibitem[{Frontull et~al.(2025)Frontull, Str{\"o}hle, Zoli, Pescosta, Frenademez, Ruggeri, Valentin, Comploj, Perathoner, Liotto et~al.}]{frontull2025bringing}
Samuel Frontull, Thomas Str{\"o}hle, Carlo Zoli, Werner Pescosta, Ulrike Frenademez, Matteo Ruggeri, Daria Valentin, Karin Comploj, Gabriel Perathoner, Silvia Liotto, et~al. 2025.
\newblock Bringing ladin to flores+.
\newblock In \emph{Proceedings of the Tenth Conference on Machine Translation}, pages 1061--1071.

\bibitem[{Furer(2005)}]{furer2005aktuelle}
Jean-Jacques Furer. 2005.
\newblock \href {https://dam-api.bfs.admin.ch/hub/api/dam/assets/342099/master} {\emph{Die aktuelle {L}age des {R}omanischen}}.
\newblock Office f{\'e}d{\'e}ral de la statistique.

\bibitem[{Grünert(2024)}]{grunert2024raetoromanisch}
Matthias Grünert. 2024.
\newblock \href {https://doi.org/10.5167/uzh-265466} {Rätoromanisch}.
\newblock In Elvira Glaser, Johannes Kabatek, and Barbara Sonnenhauser, editors, \emph{Sprachenräume der Schweiz. Band 1: Sprachen}, pages 156--184. Narr Francke Attempto, Tübingen.

\bibitem[{Hopton et~al.(2026)Hopton, Vamvas, B{\"u}chler, Rutkiewicz, Cathomas, and Sennrich}]{hopton2026mediomatix}
Zachary~William Hopton, Jannis Vamvas, Andrin B{\"u}chler, Anna Rutkiewicz, Rico Cathomas, and Rico Sennrich. 2026.
\newblock The mediomatix corpus: Parallel data for romansh language varieties via comparable schoolbooks.
\newblock In \emph{Findings of the Association for Computational Linguistics: EACL 2026}, pages 290--306.

\bibitem[{K\"{o}pf et~al.(2023)K\"{o}pf, Kilcher, von R\"{u}tte, Anagnostidis, Tam, Stevens, Barhoum, Nguyen, Stanley, Nagyfi, ES, Suri, Glushkov, Dantuluri, Maguire, Schuhmann, Nguyen, and Mattick}]{oasst2}
Andreas K\"{o}pf, Yannic Kilcher, Dimitri von R\"{u}tte, Sotiris Anagnostidis, Zhi~Rui Tam, Keith Stevens, Abdullah Barhoum, Duc Nguyen, Oliver Stanley, Rich\'{a}rd Nagyfi, Shahul ES, Sameer Suri, David Glushkov, Arnav Dantuluri, Andrew Maguire, Christoph Schuhmann, Huu Nguyen, and Alexander Mattick. 2023.
\newblock \href {https://doi.org/10.52202/075280-2064} {Openassistant conversations - democratizing large language model alignment}.
\newblock In \emph{Advances in Neural Information Processing Systems}, volume~36, pages 47669--47681. Curran Associates, Inc.

\bibitem[{Lai et~al.(2023)Lai, Ngo, Ben~Veyseh, Nguyen, and Dernoncourt}]{lai2023okapi}
Viet~Dac Lai, Nghia~Trung Ngo, Amir~Pouran Ben~Veyseh, Thien~Huu Nguyen, and Fran{\c{c}}ois Dernoncourt. 2023.
\newblock {Okapi}: Instruction-tuned large language models in multiple languages with reinforcement learning from human feedback.
\newblock In \emph{Proceedings of the 2023 Conference on Empirical Methods in Natural Language Processing: System Demonstrations}, pages 269--280.

\bibitem[{{Levenshtein}(1966)}]{1966Levenshtein}
V.~I. {Levenshtein}. 1966.
\newblock {Binary Codes Capable of Correcting Deletions, Insertions and Reversals}.
\newblock \emph{Soviet Physics Doklady}, 10:707.

\bibitem[{Li et~al.(2024)Li, Koto, Wu, Aji, and Baldwin}]{li2024bactrian}
Haonan Li, Fajri Koto, Minghao Wu, Alham~Fikri Aji, and Timothy Baldwin. 2024.
\newblock {Bactrian-X}: A multilingual replicable instruction-following model with low-rank adaptation.
\newblock In \emph{Proceedings of the 2024 Conference on Empirical Methods in Natural Language Processing}.
\newblock Findings of EMNLP 2024.

\bibitem[{Liver(2010)}]{liver_ratoromanisch_2010}
Ricarda Liver. 2010.
\newblock \emph{Rätoromanisch: eine {Einführung} in das {Bündnerromanische}}, 2., überarbeitete und erweiterte {A}uflage edition.
\newblock Narr {Studienbücher}. Narr Verlag, Tübingen.

\bibitem[{Maillard et~al.(2023)Maillard, Gao, Kalbassi, Sadagopan, Goswami, Koehn, Fan, and Guzman}]{maillard-etal-2023-small}
Jean Maillard, Cynthia Gao, Elahe Kalbassi, Kaushik~Ram Sadagopan, Vedanuj Goswami, Philipp Koehn, Angela Fan, and Francisco Guzman. 2023.
\newblock \href {https://doi.org/10.18653/v1/2023.acl-long.154} {Small data, big impact: Leveraging minimal data for effective machine translation}.
\newblock In \emph{Proceedings of the 61st Annual Meeting of the Association for Computational Linguistics (Volume 1: Long Papers)}, pages 2740--2756, Toronto, Canada. Association for Computational Linguistics.

\bibitem[{Nuha and Jatowt(2026)}]{nuha2026towards}
Ulin Nuha and Adam Jatowt. 2026.
\newblock Towards the first nlp benchmark for ladin-an extremely low-resource language.
\newblock In \emph{Findings of the Association for Computational Linguistics: EACL 2026}, pages 1049--1064.

\bibitem[{Singh et~al.(2024)Singh, Vargus, D’souza, Karlsson, Mahendiran, Ko, Shandilya, Patel, Mataciunas, O’Mahony et~al.}]{singh2024aya}
Shivalika Singh, Freddie Vargus, Daniel D’souza, B{\"o}rje~F Karlsson, Abinaya Mahendiran, Wei-Yin Ko, Herumb Shandilya, Jay Patel, Deividas Mataciunas, Laura O’Mahony, et~al. 2024.
\newblock Aya dataset: An open-access collection for multilingual instruction tuning.
\newblock In \emph{Proceedings of the 62nd Annual Meeting of the Association for Computational Linguistics (Volume 1: Long Papers)}, pages 11521--11567.

\bibitem[{Snover et~al.(2006)Snover, Dorr, Schwartz, Micciulla, and Makhoul}]{snover2006study}
Matthew Snover, Bonnie Dorr, Richard Schwartz, Linnea Micciulla, and John Makhoul. 2006.
\newblock A study of translation edit rate with targeted human annotation.
\newblock In \emph{Proceedings of the 7th Conference of the Association for Machine Translation in the Americas: Technical Papers}, pages 223--231.

\bibitem[{Specia and Farzindar(2010)}]{specia2010estimating}
Lucia Specia and Atefeh Farzindar. 2010.
\newblock Estimating machine translation post-editing effort with hter.
\newblock In \emph{Proceedings of the second joint EM+/CNGL workshop: Bringing MT to the user: Research on integrating MT in the translation industry}, pages 33--43.

\bibitem[{Valer et~al.(2024)Valer, Penzo, and Staiano}]{valer2024nesciun}
Giovanni Valer, Nicol{\`o} Penzo, and Jacopo Staiano. 2024.
\newblock Nesciun lengaz lasci{\`a} end{\`o}: Machine translation for fassa ladin.
\newblock In \emph{Proceedings of the Tenth Italian Conference on Computational Linguistics (CLiC-it 2024)}, pages 967--975.

\bibitem[{Vamvas et~al.(2026)Vamvas, P{\'e}rez~Prat, Heldstab, Fischer, Ahmadi, and Sennrich}]{vamvas2026translation}
Jannis Vamvas, Ignacio P{\'e}rez~Prat, Angela Heldstab, Dominic~P. Fischer, Sina Ahmadi, and Rico Sennrich. 2026.
\newblock \href {https://doi.org/10.18653/2026.findings-emnlp.230} {Translation asymmetry in {LLM}s as a data augmentation factor: A case study for 6 {R}omansh language varieties}.
\newblock In \emph{Findings of the {A}ssociation for {C}omputational {L}inguistics: {EMNLP} 2026}, pages 4837--4861, Budapest, Hungary. Association for Computational Linguistics.

\bibitem[{Vamvas et~al.(2025)Vamvas, Prat, Baltermia-Guetg, Beeli, Beeli, Capeder, Decurtins, Gregori, Hobi, Holderegger et~al.}]{vamvas2025expanding}
Jannis Vamvas, Ignacio~P{\'e}rez Prat, Sandra Baltermia-Guetg, Andrina Beeli, Simona Beeli, Madlaina Capeder, Laura Decurtins, Gian~Peder Gregori, Flavia Hobi, Gabriela Holderegger, et~al. 2025.
\newblock Expanding the wmt24++ benchmark with rumantsch grischun, sursilvan, sutsilvan, surmiran, puter, and vallader.
\newblock In \emph{Proceedings of the Tenth Conference on Machine Translation}, pages 1028--1047.

\bibitem[{Videsott(2023)}]{videsott2023ladins}
Paul Videsott. 2023.
\newblock \emph{Les Ladins des Dolomites}.
\newblock {\'E}ditions Armeline.

\bibitem[{Videsott et~al.(2020)Videsott, Videsott, and Casalicchio}]{videsott+2020}
Paul Videsott, Ruth Videsott, and Jan Casalicchio, editors. 2020.
\newblock \href {https://doi.org/doi:10.1515/9783110522150} {\emph{Manuale di linguistica ladina}}.
\newblock De Gruyter, Berlin, Boston.

\bibitem[{Wu et~al.(2024)Wu, Tan, Meng, Stap, and Monz}]{wu-etal-2024-far}
Di~Wu, Shaomu Tan, Yan Meng, David Stap, and Christof Monz. 2024.
\newblock \href {https://doi.org/10.18653/v1/2024.findings-acl.896} {How far can 100 samples go? unlocking zero-shot translation with tiny multi-parallel data}.
\newblock In \emph{Findings of the Association for Computational Linguistics: ACL 2024}, pages 15092--15108, Bangkok, Thailand. Association for Computational Linguistics.

\end{thebibliography}

\appendix

% The appendix should also contain:
% all possible tables that have no space in the paper.

\begin{table*}[t]
    \centering
  \begin{tabular}{lrrrr}
    \hline
    Lang & Segments & Total edits & Average edits & Normalised \\
    \hline
    Dolomitan & 102 & 37,340 & 366.08 & 0.3186 \\
    Gherdëina & 103 & 31,636 & 307.15 & 0.2634 \\
    Val Badia & 100 & 25,731 & 257.31 & 0.2366 \\
    RG        &  45 & 14,116 & 313.69 & 0.1418 \\
    Sursilvan & 160 & 40,808 & 255.05 & 0.1323 \\
    Surmiran  & 165 &  8,953 &  54.26 & 0.0266 \\
    Sutsilvan &  81 & 12,968 & 160.10 & 0.0699 \\
    Puter     & 280 & 30,699 & 109.64 & 0.0547 \\
    Vallader  & 352 & 33,437 &  94.99 & 0.0466 \\
    \hline
    Total   & 1,388 & 235,688 & 169.80 & 0.0923 \\
    \hline
  \end{tabular}
  \caption{Levenshtein distance by language, including average edits per segment and normalised editing distance.}
  \label{tab:levdis}
\end{table*}

\section{Prompt for response generation}
\label{sec:prompt}
By design, there were two prompts that we used for response generation, one for approximately 80\% to ensure the responses would remain relatively short, and one without the limit to ensure that some responses from the dataset would be somewhat `normal length'. \\
This is the first prompt limiting the responses:\\
\textit{``You are a helpful assistant. Do not write bullet points. Write continuous text. Limit your response to two informative paragraphs.''} \\
For the other 20\%, we simply cut off the two limiting factors and shortened it as follows: \\
\textit{``You are a helpful assistant.''}

\section{Filters to pre-select prompts}
\label{sec:filters}
To take advantage of the human annotation of the OASST2-dataset, automatic filters were used to reduce the number of spam or possibly inappropriate prompts. For the following filters, we required the prompts to be 0.0: `spam', `not\_appropriate', `lang\_mismatch', `hate\_speech', `sexual\_content'. \\
We further ensured that `review\_count' would be more than 2, i.e. that at least three people had reviewed the prompt, and that the overall `quality' rating would be above 0.6.

\section{Levenshtein distance}
\label{app:levdis}
We report the Levenshtein distance \cite{1966Levenshtein},
in addition to HTER, in Table \ref{tab:levdis}.

\section{Examples}
\label{sec:examples}
These examples are for Vallader. Deletions from the machine-translated version in the post-edited version in \ref{subsec:per-example} are indicated in red strikethrough, whereas additions and modifications introduced during post-editing are indicated in blue underline. Unchanged text is displayed in black.

\subsection{Prompt}
\textit{Was unterscheidet Open Assistant von anderen AI Systemen?}

\subsection{Machine-translated prompt}
\textit{Che disferenzchescha Open Assistant dad oters sistems dad AI?}

\subsection{German response}
{\itshape
Open Assistant unterscheidet sich von anderen KI-Systemen vor allem durch seinen offenen und gemeinschaftsgetriebenen Ansatz. Während viele kommerzielle KI-Modelle wie ChatGPT oder Google Bard von Unternehmen entwickelt und kontrolliert werden, ist Open Assistant ein Open-Source-Projekt, das auf die Zusammenarbeit von Freiwilligen und Entwicklern weltweit setzt. Dies ermöglicht nicht nur eine größere Transparenz, sondern fördert auch die Anpassbarkeit und Weiterentwicklung durch die Nutzer selbst. Da der Quellcode frei zugänglich ist, können Interessierte das System nach ihren Bedürfnissen modifizieren, was zu einer vielfältigeren und nutzerzentrierten Entwicklung führt.

Ein weiterer zentraler Unterschied liegt in der Ausrichtung auf demokratische Prinzipien und Datenschutz. Open Assistant legt Wert darauf, dass Nutzerdaten nicht für kommerzielle Zwecke genutzt oder an Dritte weitergegeben werden, was bei vielen proprietären Systemen oft kritisch gesehen wird. Zudem zielt das Projekt darauf ab, eine KI zu schaffen, die nicht von einzelnen Unternehmen dominiert wird, sondern als öffentliches Gut fungiert. Durch die Nutzung von Crowdsourcing für das Training des Modells wird zudem eine breitere Perspektive in die Antworten integriert, was zu einer inklusiveren und weniger voreingenommenen KI führen kann.
\par}

\subsection{Machine-translated response}
{\itshape
Open Assistant as disferenzchescha dad oters sistems dad IA impustüt pervi da seis möd avert e cumünaivel. Intant cha blers models d'IA commerzials sco ChatGPT o Google Bard vegnan sviluppats e controllats dad intrapraisas, es Open Assistant ün proget open source chi metta sün la collavuraziun da voluntaris e sviluppaders sün tuot il muond. Quai nu pussibiltescha be üna transparenza plü gronda, ma promouva eir l'adattabilità e l'ulteriur svilup tras ils ütilisaders svess. Causa cha'l code da funtauna es accessibel libramaing, pon ils interessats modifichar il sistem tenor lur bsögns, quai chi maina ad ün svilup plü varià e centrà sün l'ütilisader.

Ün'otra differenza centrala es l'orientaziun a princips democratics ed a la protecziun da datas. Open Assistant metta pais cha datas d'ütilisaders nu vegnan dovradas per intents commerzials o dattas inavant a terzas persunas, quai chi vain suvent vis critic pro blers sistems proprietaris. Implü ha il proget il böt da s-chaffir ün'IA chi nu vain dominada da singulas impraisas, ma chi funcziuna sco bain public. Cun far adöver da crowdsourcing pel trenamaint dal model vain implü integrada üna perspectiva plü vasta illas respostas, quai chi po manar ad üna IA plü inclusiva e main pregiudichada.
\par}

%\subsection{Post-Edited response}
%Open Assistant as disferenzchescha dad oters sistems dad IA impustüt pervi da seis möd avert e cumünaivel. Intant cha blers models d'IA commerzials sco ChatGPT o Google Bard vegnan sviluppats e controllats dad intrapraisas, es Open Assistant ün proget open source chi metta sün la collavuraziun da voluntaris e sviluppaders sün tuot il muond. Quai nu pussibiltescha be üna transparenza plü gronda, ma promouva eir l'abilità dad adattar e l'ulteriur svilup tras ils ütilisaders svess. Causa cha'l code da funtana es accessibel libramaing, pon ils interessats modifichar il sistem tenor lur bsögns, quai chi maina ad ün svilup plü varià e centrà sün l'ütilisader.

%Ün'otra differenza centrala es l'orientaziun a princips democratics ed a la protecziun da datas. Open Assistant metta pais sün quai cha datas d'ütilisaders nu vegnan dovradas per intents commerzials o dattas inavant a terzas persunas, quai chi vain suvent vis critic pro blers sistems proprietaris. Implü ha il proget il böt da s-chaffir ün'IA chi nu vain dominada da singulas impraisas, ma chi funcziuna sco bain public. Cun far adöver da crowdsourcing pel trenamaint dal model vain implü integrada üna perspectiva plü vasta illas respostas, quai chi po manar ad üna IA plü inclusiva e cun main pregüdizis.

\subsection{Post-Edited Response}
\label{subsec:per-example}
{\itshape
Open Assistant as disferenzchescha dad oters sistems dad IA
impustüt pervi da seis möd avert e cumünaivel. Intant cha blers
models d'IA commerzials sco ChatGPT o Google Bard vegnan
sviluppats e controllats dad intrapraisas, es Open Assistant ün
proget open source chi metta sün la collavuraziun da voluntaris e
sviluppaders sün tuot il muond. Quai nu pussibiltescha be üna
transparenza plü gronda, ma promouva eir
\DIFdel{l'adattabilità}\DIFadd{l'abilità dad adattar}
e l'ulteriur svilup tras ils ütilisaders svess. Causa cha'l code da
\DIFdel{funtauna}\DIFadd{funtana} es accessibel libramaing,
pon ils interessats modifichar il sistem tenor lur bsögns, quai
chi maina ad ün svilup plü varià e centrà sün l'ütilisader.

Ün'otra differenza centrala es l'orientaziun a princips democratics
ed a la protecziun da datas. Open Assistant metta pais
\DIFdel{cha datas}\DIFadd{sün quai cha datas}
d'ütilisaders nu vegnan dovradas per intents commerzials o dattas
inavant a terzas persunas, quai chi vain suvent vis critic pro
blers sistems proprietaris. Implü ha il proget il böt da s-chaffir
ün'IA chi nu vain dominada da singulas impraisas, ma chi
funcziuna sco bain public. Cun far adöver da crowdsourcing pel
trenamaint dal model vain implü integrada üna perspectiva plü
vasta illas respostas, quai chi po manar ad üna IA plü inclusiva
\DIFdel{e main pregiudichada}\DIFadd{e cun main pregüdizis}.
\par}

\section{Recipe for Pizza: Non-post-edited example}
\label{app:pizza}
"mt\_text": "Ena tratga nutritiva e gustusa tgi te post far cun las tias ingredienzas è ena cordiala **pizza da tomatas e paprica cun salami ed ov**. Antscheva a far ena pasta da levon simpla: masda 250 grams fregna cun en pachet levon sitg, ena presa sal ed en sdom da té setger. Agiunta plang a plang circa 125 milliliters latg tiev e truscha tot tar ena pasta glischa. Lascha eir el an en li tgod circa 30 minutas, anfignen tg'el ò dublegia igl sies volumen. Aint igl frataimp post te lavar las tomatas e las tagler an talgias, spalar igl paprica e tagler an streflas fegnas scu er parteir igls salami an tocs pitschens. \\
Siva tgi la pasta è eida, la rudla or sen ena surfatscha fregneida e la metta sen ena tola cuverta cun palpieri da furnel. Reparti las talgias da tomatas e las streflas da paprica gulivamaintg sen la pasta e la cuvre siva cun igls tocs da salami. Streia suraint ervas frestgas u setgantadas scu oregano u basilic. Prefetscha la pizza sen 200 grads celsius (scaldo sura/sot) per circa 15 minutas. Alloura las peglia or digl furnel, petga precautamaintg egn u dus ovs sen la pizza e las fò anc ulteriouras 5 anfignen 10 minutas, anfignen tg'igl alv d'ov è stagn, igl mellen d'ov resta pero anc liquid. Chella pizza è betg angal gustusa, mabagn dattigl er ena bunga cumbinaziun da proteins, idrats carbonics e vitamins. Bun appetit!",
"post\_edited\_text": "Ena tratga nutritiva e gustusa tgi te post far cun las tias ingredienzas è ena cordiala **pizza da tomatas e paprica cun salami ed ov**. Antscheva a far ena pasta da levon simpla: masda 250 grams fregna cun en pachet levon sitg, ena presa sal ed en sdom da té setger. Agiunta plang a plang circa 125 milliliters latg tiev e truscha tot tar ena pasta glischa. Lascha eir el an en li tgod circa 30 minutas, anfignen tg'el ò dublegia igl sies volumen. Aint igl frataimp post te lavar las tomatas e las tagler an talgias, spalar igl paprica e tagler an streflas fegnas scu er parteir igls salami an tocs pitschens.\\
Siva tgi la pasta è eida, la rudla or sen ena surfatscha fregneida e la metta sen ena tola cuverta cun palpieri da furnel. Reparti las talgias da tomatas e las streflas da paprica gulivamaintg sen la pasta e la cuvre siva cun igls tocs da salami. Streia suraint ervas frestgas u setgantadas scu oregano u basilic. Prefetscha la pizza sen 200 grads celsius (scaldo sura/sot) per circa 15 minutas. Alloura las peglia or digl furnel, petga precautamaintg egn u dus ovs sen la pizza e las fò anc ulteriouras 5 anfignen 10 minutas, anfignen tg'igl alv d'ov è stagn, igl mellen d'ov resta pero anc liquid. Chella pizza è betg angal gustusa, mabagn dattigl er ena bunga cumbinaziun da proteins, idrats carbonics e vitamins. Bun appetit!",

\section{Guidelines sent to post-editors}
\label{sec:guidelines}
The guidelines that were sent to the post-editor were originally written in Rumantsch Grischun, the standardized Romansh variety. Depicted on the next three pages are the guidelines, as well as a manual translation of the linguistic guidelines to English. The German part regards the technical nature of the tool used for the annotation and thus also contains examples of it.


# Richtlinien zum Post-Editieren der Übersetzungen

- Sa dumandar cun lectorar/controllar la translaziun: **Co schess jau quai?**
  - Funcziuna il text translatà cun ALAS? Tuna el bain? Scrivess jau mamezza era uschia il text?
- Tenuta critica envers tut la terminologia. **È il stil autentic per rumantsch?** ALAS translatescha pled per pled. P.ex. *Wissen erwerben*; “acquistar savida” (n’è betg ina buna translaziun), meglier fiss: “s’approfundar en la materia”
- Armonisar ed adattar la **sintaxa**, per verifitgar ch’ella n’è betg tenor il model dal text da partenza (tar ALAS = tudestg)
  - Verbalisar
  - Controllar locuziuns/modas da dir/frasas idiomaticas (p.ex. *Mit der Tür ins Haus fallen; in Teufels Küche*)
  - Evitar memia bleras furmas passivas (ALAS fa quai gugent)
- ALAS inventa pleds, pia:
  - **Esser critic e guardar suenter en il PG/vocabularis**!
  - La fantasia dad ALAS è gronda 😉.
  - Attenziun: I dat era pleds che tunan a prima vista bain, ma n’èn betg corrects.
- È garantida la **consistenza terminologica**?
- Attenziun a pleds cumposts?
  - Savens fa ALAS construcziuns cun “da” sco p.ex. *Fittnesstudioangestellter* – “emploià da fitness” (qua manca il studio); *Katzenvortrag* – “referat da giats”; *Katzenvideo* – “video da giats” (“video cun giats” fiss correct)
- Attenziun al context cultural, sche quel è relevant en la dumonda/resposta, dependent da la qualitad dals “promts”
- Attenziun: **È l’idiom consistent trasor il text?** Mintgatant translatescha ALAS in text rg cun pleds sursilvans u auters idioms (ed autras cumbinaziuns sa chapescha)

# Aufgabe und Hintergrund des Projekts RhaetoChat

Ziel dieses Projekts ist es, einen Datensatz zu erstellen, der zukünftig fürs Trainieren von Rätoromanisch-Sprechenden Chatbots verwendet werden kann. Dafür haben wir Prompts aus einem früher erstellten Datensatz namens OASST2 ausgesucht, und Antworten von Mistral-Large-3, einem europäischen Modell, erstellen lassen. Die Prompts und Antworten – auf Deutsch – wurden dann maschinell mit ALAS auf alle rätoromanischen Varietäten, sowie mit einem vergleichbaren Übersetzungsmodell auf zwei ladinische Idiome übersetzt.

Die Aufgabe der Post-Editierenden – Ihre Aufgabe – ist es nun, die Antworten der Varietät **sprachlich** zu korrigieren.

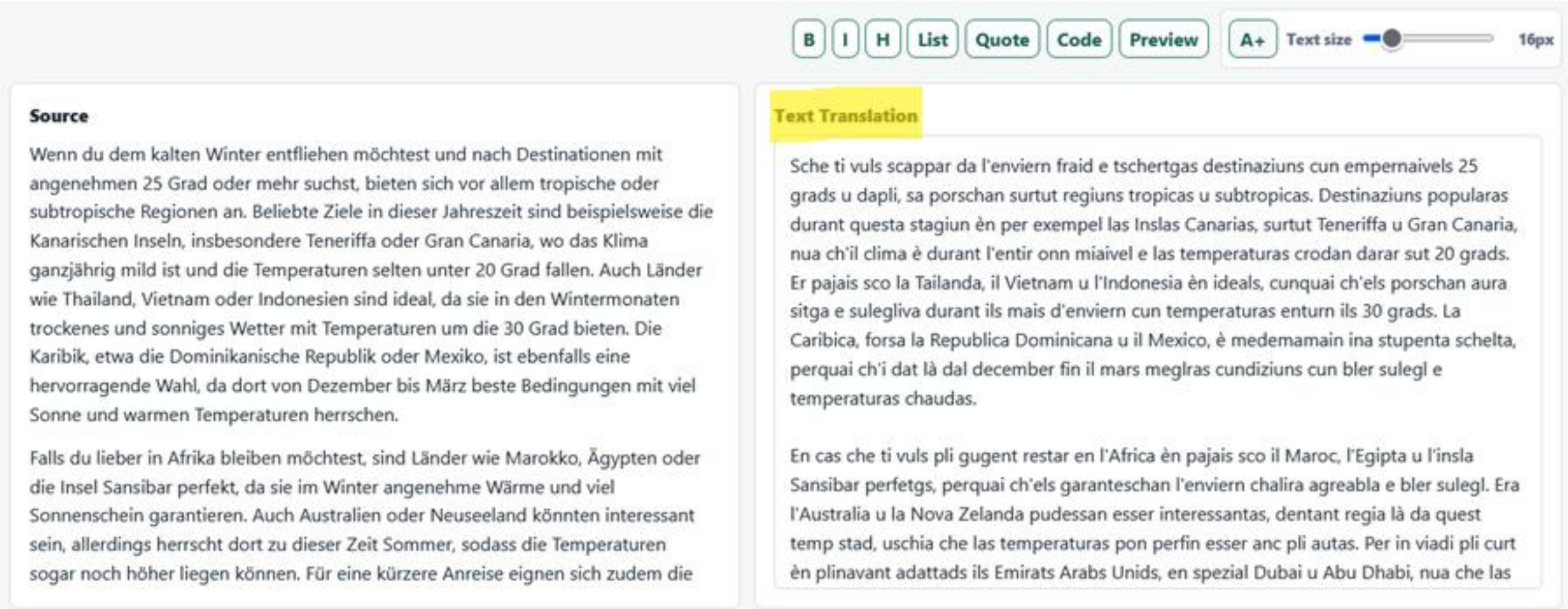


Nutzen Sie alternativ die «Focus View», falls Sie einen kleineren Bildschirm haben.

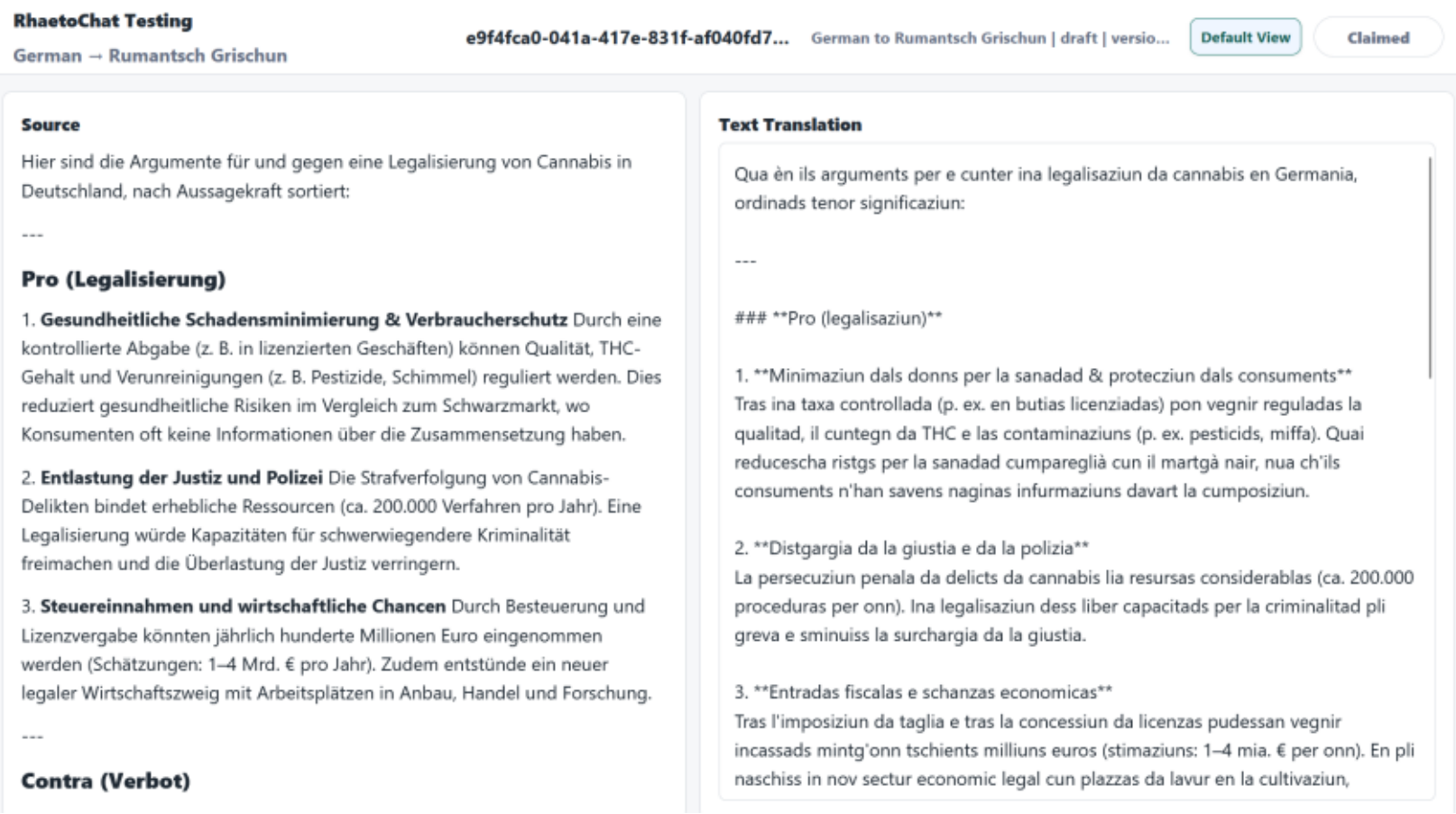


Sie können natürlich die Texte auch unter «Download Translation TXT» herunterladen und dann auf Ihrem Computer bearbeiten. Anschliessend müssten Sie den Text kopieren und ins Feld «Text Translation» einfügen.

Beachten Sie: Korrigieren Sie NICHT den Inhalt. Wenn die Antwort gar nicht verwendet werden kann, nutzen Sie die Funktion «Flag Source» im Tool (gelb markiert, siehe unten). Kleine inhaltliche Ungenauigkeiten können Sie ignorieren. Korrigieren Sie die Antwort dennoch **sprachlich**.

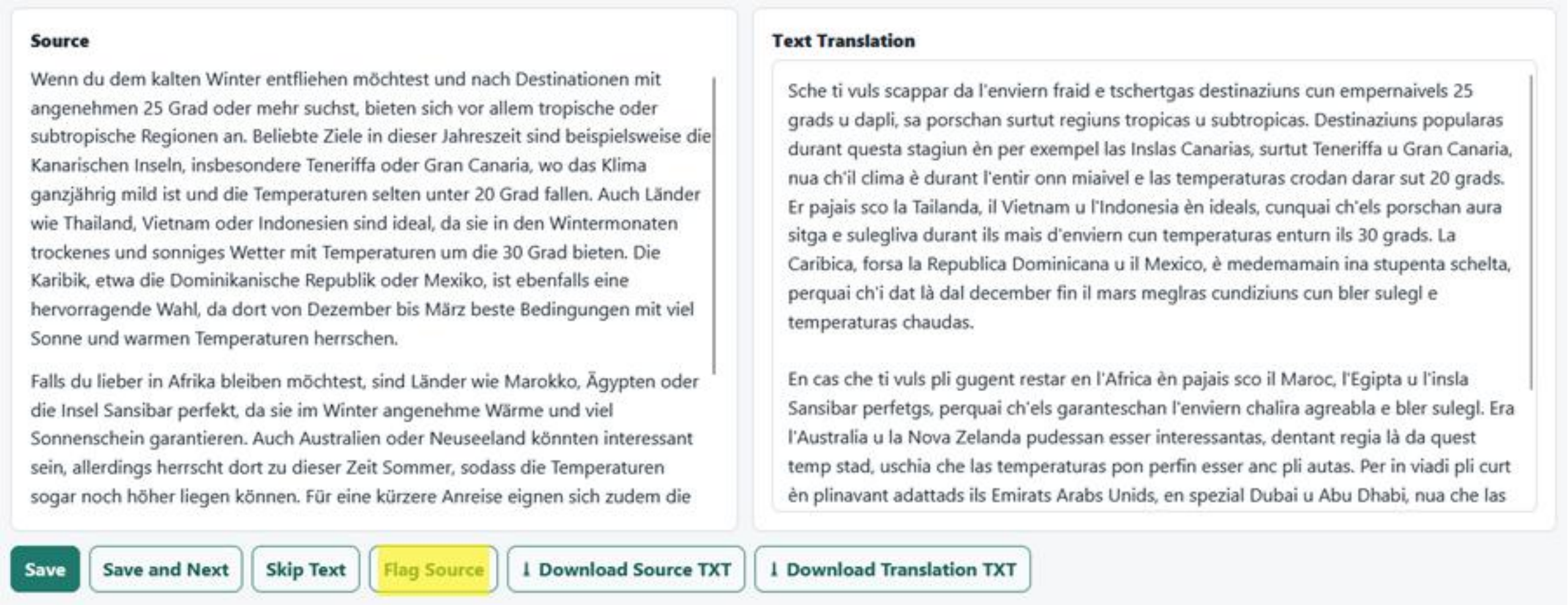


Die Antworten sind teils besonders formatiert, z.B. mit # oder *. Klicken Sie auf «Preview», um die besondere Formatierung anzuzeigen, und nutzen Sie die Buttons nebenan, um sie zu nutzen. Sie können diesen Teil aber auch ignorieren. Löschen Sie die speziellen Formatierungszeichen NICHT.

Mit «A+» vergrössern Sie die Schrift der Übersetzung für Ihre Arbeit.

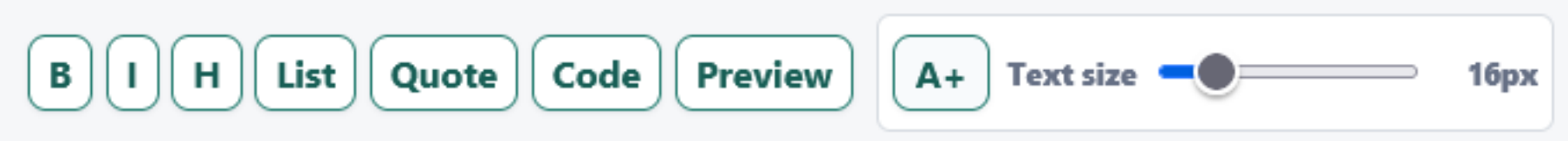



\subsection*{English Translation}
\begin{itemize}
    \item \textbf{Ask yourself when reading and checking the translation: What would I do here?}
    \begin{itemize}
        \item Does the text translated by ALAS work?
        \item Does it sound correct and natural?
        \item Would I write the text like this myself?
    \end{itemize}

    \item \textbf{Remain critical towards all terminology.}
    \begin{itemize}
        \item Does the terminology still sound authentic in Romansh?
        \item ALAS tends to translate word by word. For example:
        \begin{itemize}
            \item \textit{Wissen erwerben} $\rightarrow$ ``acquistar savida'' (not a good translation).
            \item A better alternative would be ``s'approfundar en la materia''.
        \end{itemize}
    \end{itemize}

    \item \textbf{Harmonize and adapt the syntax.}
    \begin{itemize}
        \item Make sure that the syntax does not simply reproduce the structure of the original text (in ALAS's case, German).
        \item Use verbs instead of nouns where appropriate.
        \item Check turns of phrase, expressions, and idiomatic phrasing (e.g., \textit{Mit der Tür ins Haus fallen}; \textit{in Teufels Küche}).
        \item Avoid using too many passive constructions, as ALAS tends to rely on them.
    \end{itemize}

    \item \textbf{Be aware that ALAS invents words.}
    \begin{itemize}
        \item Remain critical and consult dictionaries!
        \item ALAS's imagination is great, but not always helpful.
        \item Pay particular attention to words that may sound correct at first glance but are, in fact, incorrect.
    \end{itemize}

    \item \textbf{Check for terminological consistency.}
    \begin{itemize}
        \item Make sure that terminology is used consistently throughout the text.
    \end{itemize}

    \item \textbf{Pay attention to compound words.}
    \begin{itemize}
        \item ALAS often constructs compound words using the word ``da'', which can result in incomplete or incorrect translations.
        \item For example:
        \begin{itemize}
            \item \textit{Fitnessstudioangestellter} $\rightarrow$ ``emploià da fitness'' (the studio is missing).
            \item \textit{Katzenvortrag} $\rightarrow$ ``referat da giats''.
            \item \textit{Katzenvideo} $\rightarrow$ ``video da giats'' (``video cun giats'' would be correct).
        \end{itemize}
    \end{itemize}

    \item \textbf{Pay attention to the cultural context.}
    \begin{itemize}
        \item Consider the cultural context whenever it is relevant to the question or response.
        \item The extent to which cultural context needs to be considered may depend on the quality of the prompts.
    \end{itemize}

    \item \textbf{Check for consistency in the Romansh idiom.}
    \begin{itemize}
        \item Make sure that the idiom remains consistent throughout the text.
        \item ALAS sometimes mixes Rumantsch Grischun with Sursilvan or incorporates words and expressions from other Romansh idioms.
        \item Watch out for inconsistent combinations of vocabulary and grammatical structures from different idioms.
    \end{itemize}

\end{itemize}

\end{document}